\documentclass{article}
\ifdefined\pdfminorversion\pdfminorversion=7\fi
\ifdefined\pdfsuppressptexinfo\pdfsuppressptexinfo=15\fi
\usepackage{microtype}
\usepackage{graphicx,booktabs,multirow,array,xcolor,colortbl,amsmath,tikz}
\ifdefined\VaCReview
  \usepackage[nohyperref]{icml2027}
\else
  \usepackage[preprint,nohyperref]{icml2027}
  \usepackage{etoolbox}
  \patchcmd{\printAffiliationsAndNotice}
    {\bf AUTHORERR: Missing \textbackslash{}icmlcorrespondingauthor.}
    {}{}{\PackageError{VaC}{Check the preprint affiliation block}{}}
  \makeatletter
  \patchcmd{\printAffiliationsAndNotice}
    {\par\ \\ \Notice@String}
    {}{}{\PackageError{VaC}{Check the preprint notice}{}}
  \makeatother
\fi
\DeclareMathSizes{7.5}{7}{5}{5}
\definecolor{vacFirst}{HTML}{FBE2D8}
\definecolor{vacSecond}{HTML}{FFF0D9}
\definecolor{vacOurs}{gray}{0.95}

\icmltitlerunning{VaC}
\def\vacimages{vac/print}
\def\vyimage{\vacimages/teaser/yacht48.png}
\ifdefined\pdfcompresslevel\pdfcompresslevel=9\fi
\ifdefined
\fi

\begin{document}
\twocolumn[
  \icmltitle{Video-as-Code: Compressing Videos into Executable Scene Programs}
  \begin{icmlauthorlist}
    \icmlauthor{Yiyan Wang}{utokyo}
    \icmlauthor{Ziyue Zeng}{waseda}
    \icmlauthor{Runwu Shi}{science}
    \icmlauthor{Tetsuo Shibuya}{utokyo}
  \end{icmlauthorlist}
  \icmlaffiliation{utokyo}{The University of Tokyo, Tokyo, Japan}
  \icmlaffiliation{waseda}{Waseda University, Tokyo, Japan}
  \icmlaffiliation{science}{Institute of Science Tokyo, Tokyo, Japan}
  \ifdefined\VaCReview
    \icmlcorrespondingauthor{}{}
  \fi
  \icmlkeywords{video compression, program synthesis, neural rendering, coding agents}
  \vskip 0.3in
]
\printAffiliationsAndNotice{}

\suppressfloats[t]%
\begin{figure}[t]
\centering
\begin{minipage}{\columnwidth}%
\centering\noindent\input{vac/teaser_body}\par
\caption{\input{vac/teaser_caption}}\label{fig:vac-teaser}%
\end{minipage}%
\end{figure}%

\begin{abstract}
Computer graphics can render an entire video from a compact description of a moving scene. Recent advances in large language models (LLMs) enable coding agents to interpret visual scenes and generate code to recreate them. What if we used code to compress video? We present Video-as-Code (VaC), in which a coding agent first writes a program to reconstruct the scene in 3D and then compresses the program and its data under a given bit budget. We introduce a two-level optimization framework in which the agent revises the program structure and allocates bits, while gradients refine continuous scene parameters. To encode fine visual details efficiently, our differentiable shading module combines compact neural textures with a neural shader shared across the entire video. On UVG and HEVC-B at 0.010–0.015 bits per pixel, VaC achieves the lowest average LPIPS, DISTS, and FID among the evaluated methods, while surpassing GLC-Video, GVC-RT, and YODA by 3.48–4.14 dB in PSNR.
\end{abstract}
\setlength{\parskip}{6pt plus 1.5pt}
\frenchspacing
\section{Introduction}
\label{sec:introduction}

In 1965, Kenneth Knowlton described how he used just 2,000 lines of BEFLIX code to generate a 17-minute animated film with approximately 25,000 frames~\citep{knowlton1965movies}.
In the decades since, computer graphics has taken this idea much further.
With 3D geometry, shaders, and procedural rules, complex dynamic scenes can be rendered in real time from compact representations that occupy only a fraction of the storage required for the resulting video.
Inspired by this principle, researchers explored the reverse process for video compression as early as the late 1980s~\citep{aizawa1989mbasic,harashima1989model}.
In model-based video coding, for example, the encoder transmitted 3D models and motion parameters in place of frame-by-frame pixel data, allowing the decoder to resynthesize the video.
However, limited open-world scene understanding at the time largely confined these methods to handcrafted models of a few predefined categories, such as human faces~\citep{eisert1998face}.
They struggled to generalize to arbitrary real-world videos and reproduce fine visual details, gradually falling out of favor.
Recent advances in large language models (LLMs) and coding agents have changed this landscape.
Given a video, a coding agent can interpret the scene, write code to recreate it in 3D, inspect the rendered frames, and iteratively refine the code~\citep{shen2026codebench,jiang2026codearena}.
These capabilities allow us to revisit this long-dormant idea and explore video compression through scene program synthesis.

Yet synthesizing a 3D scene program that faithfully reproduces a video does not guarantee compression.
Directly reconstructing a dynamic scene often yields dense geometry and high-resolution textures that together can take up as much space as the original compressed video, or even more.
Even when parametric surfaces or procedural rules provide a compact representation of the underlying geometry, texture maps often account for most of the bitstream.
Compressing these textures too aggressively can severely compromise visual fidelity.
To unlock the full potential of 3D representations for video compression, we must therefore look beyond storing appearance pixel by pixel.
Drawing on advances in neural rendering~\citep{thies2019deferred,vaidyanathan2023random}, we decompose scene appearance into what must be explicitly stored and what can be computed at render time.
Compressed base textures preserve the overall appearance of the scene, while a lightweight neural shader shared across the entire video combines geometric information with compact neural textures to synthesize fine-grained local details.
By reusing the same shading function across space and time, we can encode a wealth of visual detail in a small set of shared parameters and local features.

The design of such a hybrid representation depends on both the video content and the target bitrate.
Together, they determine which scene elements to share across frames, which dynamic phenomena to model procedurally, which visual details to synthesize at render time, and how to allocate the available bits among these components.
Although a coding agent can tailor a scene program to each video, prompting alone leaves two key challenges unresolved.
First, an agent must estimate a large number of continuous parameters, ranging from those governing geometry and motion to neural texture features and shader weights.
Visual inspection alone can hardly provide the required precision.
Second, the bit budget must cover all video-specific code, assets, and network weights.
A program can faithfully reproduce the source video and still be far from rate--distortion optimal.

To address these challenges, we propose \textbf{Video-as-Code} (VaC), a closed-loop video compression framework that first reconstructs a scene and then compresses its representation.
In the first stage, a coding agent uses 3D geometry, motion, materials, and procedural rules to describe the scene and how it evolves over time.
Through reconstruction error feedback and gradient-based parameter optimization, the agent progressively refines its understanding of the scene and the program that recreates it.
In the second stage, we exploit the cross-frame correspondences and shared scene structure established during reconstruction to seek a compact representation within a given bit budget.
Specifically, we introduce a differentiable shading module in which a shared neural shader synthesizes fine local details from compact neural textures, while differentiable image processing adjusts brightness, color, and contrast.
After quantizing and compressing the scene data, we once again use the source video as supervision to refine the scene parameters and compensate for compression-induced distortion.
The coding agent then uses the resulting reconstruction error and the actual size of the encoded program to iteratively refine the program structure, adjust component capacities, and reallocate bits.
Finally, since playback follows the original camera trajectory, we discard scene elements that never come into view and eliminate redundant computations.
The entire video is thus encoded as a compact, self-contained scene program (Figure~\ref{fig:vac-teaser}).
All LLM inference and parameter optimization take place at the encoder.
At the decoder, code is all you need.

We evaluate VaC on UVG~\citep{mercat2020uvg} and HEVC-B~\citep{bossen2013common}, two standard video compression benchmarks.
In the low-bitrate range of 0.010--0.015~bits per pixel (bpp), VaC achieves the lowest average LPIPS, DISTS, and FID scores among all methods evaluated, with a PSNR gain of 3.48--4.14\,dB over GLC-Video, GVC-RT, and YODA.
These results demonstrate that VaC can achieve both high perceptual quality and reconstruction fidelity.


\begingroup
\begin{figure*}[t]
\centering
\resizebox{0.98\linewidth}{!}{\input{vac/pipeline_body}}%
\par
\caption{\input{vac/pipeline_caption}}\label{fig:vac-pipeline}
\end{figure*}
\begingroup
\section{Related Work}
\label{sec:related}

\noindent\textbf{Video compression.}
Work on videotelephony in the late 1980s explored the use of parametric scene models for video compression~\citep{harashima1989model,aizawa1989mbasic}.
A decoder could animate a 3D face from a few parameters describing head motion and facial expressions~\citep{eisert1998face}, but the need for a predefined model limited the range of scenes these systems could handle.
General-purpose codecs such as H.264/AVC, HEVC, and VVC exploit temporal and spatial redundancy through motion-compensated prediction and transform coding of the residual~\citep{wiegand2003avc,sullivan2012hevc,bross2021vvc}.
More recently, neural video codecs have improved compression efficiency through end-to-end optimization~\citep{lu2019dvc} and the use of learned temporal context~\citep{li2021dcvc,jia2025dcvcrt}.
At very low bitrates, however, minimizing pixel distortion tends to smooth away fine textures~\citep{blau2019tradeoff,mentzer2020hific}.
Generative video codecs draw on learned priors to synthesize missing detail~\citep{yang2022plvc,qi2025glc,dang2026gvcrt}, substantially improving perceptual quality~\citep{xue2026s2vc,li2026yoda}.
Keeping the synthesized detail faithful to the source and consistent across frames remains a challenge~\citep{zhou2026cgvc,liu2026clipfactor}.

\noindent\textbf{Neural textures and rendering.}
Textures are a fundamental representation of surface appearance in computer graphics.
Layered Neural Atlases~\citep{kasten2021atlas} map corresponding points across video frames to a common texture space, enabling temporally consistent edits.
\citet{thies2019deferred} introduced neural textures that store learned features on a 3D mesh.
A neural renderer trained jointly with the textures converts the sampled features into images.
To compress material textures with high fidelity and support real-time random access, \citet{vaidyanathan2023random} jointly optimize quantized feature grids and a lightweight decoder.
We apply this principle to video, where repeated observations of the same surface allow a single set of features and shader weights to serve many frames.

\noindent\textbf{Code as a representation.}
As language models have become more capable of inferring programs from data, researchers have begun to explore code as a representation for both compression and visual reconstruction.
\citet{iachnyk2026synthesized} use coding agents to design lossless codecs tailored to datasets such as system logs and SQL queries.
\citet{leviathan2026compression} explores compression at the level of individual files.
A coding agent identifies patterns in each file, writes a program to regenerate the predictable content, and stores the remaining information alongside the program.
In computer graphics, recent methods recover 3D modeling operations from meshes~\citep[StepCAD,][]{nehme2026stepcad} or single images~\citep[Code-Any-Shape,][]{zheng2026codeanyshape}.
In CEVR~\citep{cui2026imagetocode}, coding agents construct entire scenes from captions by writing programs that specify object placement, lighting, and camera settings.
Benchmarks such as 4DCodeBench~\citep{shen2026codebench} and 4DCodeArena~\citep{jiang2026codearena} assess how well agents translate videos of dynamic scenes into executable programs.
Code-as-VAE~\citep{yi2026codevae} encodes videos as programs built from a fixed set of image operations.
In contrast, VaC generates a rendering program for each video and jointly optimizes its code and scene data under a single bit budget.
\par\endgroup

\section{Method}
\label{sec:method}

Given a video $X=(I_1,\ldots,I_T)$ of $T$ frames and a budget of $B$ bits, VaC synthesizes a dynamic scene program that reconstructs the video along its original camera trajectory.
The encoder jointly determines what to store in the bitstream and how to compute the remaining information at the decoder.
For instance, it can trade spatial resolution in an RGB texture for a function that recovers fine detail at many surface locations.
The bitstream stores this function only once for the entire video.
Let $P$ denote the scene program and $\theta$ its associated data.
The program specifies how to decode the data, construct the scene, and render a frame at a given time.
The data include geometry, motion controls, textures, and any learned weights.
We quantize and encode $\theta$ and package the result with the code for $P$.
Let $b$ denote the resulting bitstream and $\widehat X_b=(\widehat I_1,\ldots,\widehat I_T)$ its reconstruction, where $\widehat I_t$ is the decoded frame at time $t$.
Our coding objective is
\begin{equation}
 \min_{P,\theta}\ D(X,\widehat X_b)
 \qquad \text{subject to}\quad R(b)\leq B,
 \label{eq:vac-budget}
\end{equation}
where $D$ is the reconstruction distortion averaged over corresponding frames and $R(b)$ is the length of $b$ in bits.
This length includes all video-specific code, data, and headers.
All videos share the interpreter and runtime libraries.

As shown in Figure~\ref{fig:vac-pipeline}, we first reconstruct the scene without a rate constraint and then compress its representation under the given bit budget.
Both stages involve two levels of optimization.
A coding agent edits $P$ and initializes new components, while gradients refine the continuous parameters in $\theta$ for a fixed $P$.
Rendering errors guide the agent's revisions in both stages.
During compression, the agent also accounts for the measured cost of each component.

\begingroup
\subsection{Dynamic Scene Reconstruction}
\label{sec:reconstruction}

\noindent\textbf{Geometry and motion.}
A moving surface can cover different pixels in every frame while retaining the same appearance in its local coordinates.
This allows us to describe the surface once and encode its motion with a small set of time-varying parameters.
The agent separates camera motion from object motion by comparing frames across the clip.
It builds a 3D proxy from geometric primitives or a mesh obtained by back-projecting depth samples.
Rigidly connected parts share a transformation, while articulated parts can follow separate trajectories.
At time $t$, the renderer produces a surface correspondence map $U_t$.
For each pixel $p$, $U_t(p)$ identifies the visible surface and its local texture coordinates.
Pixels observing the same surface point in different frames thus share a texture location.
For time-varying appearance, the program can evaluate a function of these coordinates and time.

\noindent\textbf{Reconstruction feedback.}
We compare the source and rendered frames to locate persistent errors.
Squared RGB differences reveal where pixel distortion is concentrated.
We also map regional contributions to LPIPS~\citep{vacLpips} and the structure term of DISTS~\citep{vacDists} to localize perceptual errors (Appendix~\ref{app:errors}).
The agent traces these errors across frames using the surface correspondence map $U_t$.
An error that follows a surface point suggests a texture problem, while one near an occlusion boundary may arise from motion or depth ordering.
Once the agent revises the program, we hold its structure fixed and backpropagate pixel and perceptual losses to refine parameters such as camera motion and surface colors.
We test the change across frames and retain the resulting reconstruction $X^0$ as a reference for compression.

\par\endgroup

\begingroup
\subsection{Differentiable Shading}
\label{sec:shading}

Surface correspondences let us reuse a texture across frames.
To compress the texture itself, we exploit the recurrence of local patterns across the scene.
We learn a single neural shader that synthesizes these patterns from a coarse RGB texture and a compact neural texture $Z$~\citep{thies2019deferred,vaidyanathan2023random}.
The RGB texture stores base colors and $Z$ stores learned features at corresponding surface locations.
At time $t$, the renderer produces a base RGB image $Y_t$ and geometric cues $G_t$, such as surface identity.
Sampling $Z$ at the visible surface point $U_t(p)$ for each pixel $p$ gives a feature map $F_t$.
The shader $\Phi_\omega$ with weights $\omega$ predicts an RGB residual from local neighborhoods in $Y_t$, $F_t$, and $G_t$.
We reconstruct the frame as
\begin{equation}
 \begin{aligned}
 F_t(p) &= Z\bigl(U_t(p)\bigr),\\
 \widehat I_t &= \mathcal C_\psi\bigl(Y_t+\Phi_\omega(Y_t,F_t,G_t)\bigr),
 \end{aligned}
 \label{eq:vac-shading}
\end{equation}
where $\mathcal C_\psi$ is a differentiable image processing operator with parameters $\psi$ that adjust brightness, color, and contrast.
We transmit $Z$ and $\omega$ once for the entire video.
As a surface moves, the decoder uses $U_t$ to retrieve the same features for different pixels.
Since the shader also uses local color and geometry, the same one-bit feature can yield different RGB corrections at different points.
The agent chooses the resolution of $Z$ and which surface regions it covers.
It can also omit $Z$ entirely.
Where $Z$ is absent, $F_t(p)$ takes a fixed default value, and the shader can still predict a residual from $Y_t$ and $G_t$.
If the shader itself is disabled, the residual is zero and the decoder applies $\mathcal C_\psi$ directly to the base image $Y_t$.

\begin{figure*}[t]
\centering
\input{vac/rd_body}%
\par
\caption{\input{vac/rd_caption}}\label{fig:vac-rd}%
\end{figure*}

\begin{table*}[t]
\centering
\caption{\textbf{BD-metric relative to VTM-17.0 over 0.010--0.015 bpp.} We report mean differences over log bitrate. PSNR is in dB. \colorbox{vacFirst}{\textbf{Best}} and \colorbox{vacSecond}{second best} among the listed methods. GLC-Video rates are entropy estimates. See \citet{qi2025glc} for details.
}\label{tab:vac-table}%
\par
\begingroup
\centering
\fontsize{7.5}{8.6}\selectfont
\setlength{\tabcolsep}{5.353pt}\setlength{\arrayrulewidth}{0.26pt}
\renewcommand{\arraystretch}{1.16}\setlength{\aboverulesep}{0.22ex}\setlength{\belowrulesep}{0.32ex}
\newcommand{\vacM}[1]{\multicolumn{1}{c}{#1}}
\resizebox{\linewidth}{!}{%
\begin{tabular}{l|rrrr|rrrr|rrrr}
\toprule
\multirow{2}{*}[-0.32ex]{Method} & \multicolumn{4}{c|}{UVG} & \multicolumn{4}{c|}{HEVC-B} & \multicolumn{4}{c}{Average} \\
\cmidrule(lr){2-5}\cmidrule(lr){6-9}\cmidrule(lr){10-13}
 & \multicolumn{1}{c}{LPIPS$\downarrow$} & \multicolumn{1}{c}{DISTS$\downarrow$} & \multicolumn{1}{c}{PSNR$\uparrow$} & \multicolumn{1}{c|}{FID$\downarrow$} & \multicolumn{1}{c}{LPIPS$\downarrow$} & \multicolumn{1}{c}{DISTS$\downarrow$} & \multicolumn{1}{c}{PSNR$\uparrow$} & \multicolumn{1}{c|}{FID$\downarrow$} & \multicolumn{1}{c}{LPIPS$\downarrow$} & \multicolumn{1}{c}{DISTS$\downarrow$} & \multicolumn{1}{c}{PSNR$\uparrow$} & \multicolumn{1}{c}{FID$\downarrow$} \\
\midrule
DCVC-RT & +0.004 & +0.010 & \cellcolor{vacFirst}\textbf{+0.373} & +13.754 & \phantom{+}0.000 & +0.008 & \cellcolor{vacFirst}\textbf{+0.382} & +15.905 & +0.002 & +0.009 & \cellcolor{vacFirst}\textbf{+0.377} & +14.829 \\
GLC-Video & \textminus{}0.108 & \textminus{}0.060 & \textminus{}7.913 & \textminus{}23.823 & \textminus{}0.137 & \textminus{}0.058 & \textminus{}7.408 & \textminus{}46.043 & \textminus{}0.123 & \textminus{}0.059 & \textminus{}7.661 & \textminus{}34.933 \\
GVC-RT & \textminus{}0.098 & \textminus{}0.067 & \textminus{}8.068 & \textminus{}33.597 & \textminus{}0.116 & \textminus{}0.062 & \textminus{}6.835 & \textminus{}47.675 & \textminus{}0.107 & \textminus{}0.064 & \textminus{}7.451 & \textminus{}40.636 \\
S$^2$VC & \textminus{}0.069 & \textminus{}0.047 & \cellcolor{vacSecond}\textminus{}4.057 & \textminus{}17.672 & \textminus{}0.088 & \textminus{}0.051 & \textminus{}3.813 & \textminus{}35.678 & \textminus{}0.078 & \textminus{}0.049 & \cellcolor{vacSecond}\textminus{}3.935 & \textminus{}26.675 \\
YODA & \cellcolor{vacSecond}\textminus{}0.132 & \cellcolor{vacSecond}\textminus{}0.090 & \textminus{}8.290 & \cellcolor{vacSecond}\textminus{}36.607 & \cellcolor{vacSecond}\textminus{}0.162 & \cellcolor{vacSecond}\textminus{}0.095 & \textminus{}7.925 & \cellcolor{vacSecond}\textminus{}55.324 & \cellcolor{vacSecond}\textminus{}0.147 & \cellcolor{vacSecond}\textminus{}0.093 & \textminus{}8.107 & \cellcolor{vacSecond}\textminus{}45.966 \\
\cellcolor{vacOurs}\textbf{Ours} & \cellcolor{vacFirst}\textbf{\textminus{}0.148} & \cellcolor{vacFirst}\textbf{\textminus{}0.102} & \textminus{}4.169 & \cellcolor{vacFirst}\textbf{\textminus{}42.444} & \cellcolor{vacFirst}\textbf{\textminus{}0.175} & \cellcolor{vacFirst}\textbf{\textminus{}0.101} & \cellcolor{vacSecond}\textminus{}3.766 & \cellcolor{vacFirst}\textbf{\textminus{}60.834} & \cellcolor{vacFirst}\textbf{\textminus{}0.162} & \cellcolor{vacFirst}\textbf{\textminus{}0.102} & \textminus{}3.967 & \cellcolor{vacFirst}\textbf{\textminus{}51.639} \\
\bottomrule
\end{tabular}}%
\par\endgroup
\end{table*}

\subsection{Rate--Distortion Optimization}
\label{sec:compression}

\noindent\textbf{Component coding.}
A single texture can follow a moving surface across the clip.
If its appearance changes in surface coordinates, more frequent texture samples may preserve more detail than a single finer map.
The agent sets each texture's resolution and coding quality, the sampling intervals for motion and appearance, and the quantization step for each parameter group.
The encoder tracks each component's size and measures $R$ on the complete bitstream (Appendix~\ref{app:coding}).

\noindent\textbf{Parameter fitting.}
Texture compression changes the input to the shader.
We therefore fit the shader using the base texture available at playback.
With $P$ fixed, we backpropagate through Eq.~\eqref{eq:vac-shading} to update the active shading parameters, including the neural features $Z$, shader weights $\omega$, and image processing parameters $\psi$.

\par\endgroup
Let $A$ and $\widehat A$ be corresponding RGB patches sampled from the source and rendered frames across the clip.
With \mbox{$E=\widehat A-A$}, a typical shading loss is
\begin{equation}
 \begin{aligned}
 \mathcal L_{\mathrm{fit}}
 &=\lambda_p\,\mathrm{LPIPS}(\widehat A,A)
   +\lambda_d\,\mathrm{DISTS}(\widehat A,A)\\
 &\quad+\lambda_1\langle|E|\rangle+\lambda_2\langle E^2\rangle,
 \end{aligned}
 \label{eq:vac-fit}
\end{equation}
where $\langle\cdot\rangle$ averages over pixels and channels.
The weights $\lambda$ balance perceptual similarity and pixel fidelity.
A straight-through estimator~\citep{vacSte} lets us use quantized parameters in the forward pass while treating quantization as the identity in the backward pass.

\noindent\textbf{Program revision.}
\emph{Error feedback} helps the agent decide whether to revise a scene component or its encoding.
The agent compares the errors in $X^0$ and $\widehat X_b$ relative to the source $X$.
It uses the surface correspondence map $U_t$ to trace new errors to their origin.
For example, if a surface is sharp at the stored samples but blurred between them, denser temporal sampling may help more than higher texture quality.

\emph{Bit feedback} lets the agent compare edits with different costs.
We fit parameters on patches using Eq.~\eqref{eq:vac-fit} and evaluate the reconstruction distortion $D$ of each candidate on the same set of full frames (details in Appendix~\ref{app:coding}).
For candidate bitstreams $a$ and $b$ with \mbox{$R(b)>R(a)$}, the distortion reduction per additional bit is
\begin{equation}
 g(a,b)=\frac{D(X,\widehat X_a)-D(X,\widehat X_b)}
                 {R(b)-R(a)} .
 \label{eq:vac-gain}
\end{equation}
The agent uses $g$ to compare the gain per bit spent on one component with the loss per bit saved on another.
For instance, it can reduce RGB resolution to store a denser neural texture.
Since both textures feed the same shader, we refit its parameters to evaluate the combined change.
We check the size of the complete bitstream and evaluate the selected program on the full clip.

\subsection{Decoding Along the Camera Trajectory}
\label{sec:decoding}

The decoder needs surface correspondences only along the recorded camera path.
We discard geometry and texture regions that are never visible along this path. For visible surfaces, we can often combine object motion and camera projection into a function that maps motion controls directly to screen positions and depths.
The decoder rasterizes these projected surfaces to recover the correspondence map $U_t$ for shading, avoiding the cost of rebuilding the full 3D scene at each frame (details in Appendix~\ref{app:decode}).

\par\endgroup
\begin{figure*}[p]
\centering
\input{vac/spatial_body}%
\par
\caption{\input{vac/spatial_caption}}\label{fig:vac-spatial}
\end{figure*}

\begin{figure*}[p]
\centering
\input{vac/dynamic_body}%
\par
\caption{\input{vac/dynamic_caption}}\label{fig:vac-dynamic}
\end{figure*}

\section{Experiments}\label{sec:experiments}
\begin{figure}[!t]
\centering
\ifdefined\VaCReview
  \resizebox{0.91\linewidth}{!}{\input{vac/stability_body}}%
\else
  \input{vac/stability_body}%
\fi%
\par
\caption{\input{vac/stability_caption}}\label{fig:vac-stability}
\end{figure}

\noindent\textbf{Datasets and baselines.}
We use the first 96 frames of all seven UVG~\citep{mercat2020uvg} and five HEVC-B~\citep{bossen2013common} sequences at $1920\times1080$. We compare VaC with the VVC reference encoder VTM-17.0~\citep{jvet2022vtm}, \mbox{DCVC-RT}~\citep{jia2025dcvcrt}, and four generative codecs, \mbox{GLC-Video}~\citep{qi2025glc}, GVC-RT~\citep{dang2026gvcrt}, S$^2$VC~\citep{xue2026s2vc}, and YODA~\citep{li2026yoda}.

\noindent\textbf{Metrics and implementation details.}
We evaluate reconstruction quality using LPIPS with AlexNet~\citep{vacLpips}, DISTS~\citep{vacDists}, RGB PSNR, and patch-based FID~\citep{heusel2017fid,mentzer2020hific}, following S$^2$VC for patch sampling.
We use GPT-6.3 Astra in Codex as the coding agent, with Max as the default reasoning effort.
We set six bit budgets for each sequence using the sizes of two GVC-RT and four YODA bitstreams.
Appendices~\ref{app:coding} and~\ref{app:protocol} detail bit allocation and evaluation.

\begin{table}[t]
\centering
\caption{\textbf{Effect of differentiable shading.} Results are averaged over 12 sequences at each bitrate using fixed bitstreams.%
}\label{tab:vac-shading-ablation}
\begingroup
\centering
\fontsize{7.5}{8.6}\selectfont
\setlength{\tabcolsep}{2.15pt}\setlength{\arrayrulewidth}{0.26pt}
\renewcommand{\arraystretch}{1.16}\setlength{\aboverulesep}{0.22ex}\setlength{\belowrulesep}{0.32ex}
\newcommand{\vacNum}[1]{\makebox[2.75em][c]{#1}}
\newcommand{\vacBest}[1]{\cellcolor{vacFirst}\textbf{\vacNum{#1}}}
\newcommand{\vacNext}[1]{\cellcolor{vacSecond}\vacNum{#1}}
\resizebox{\linewidth}{!}{%
\begin{tabular}{@{}cl|cccccc}
\toprule
 & Mean bpp ($\times 10^{-3}$) & \vacNum{2.17} & \vacNum{3.86} & \vacNum{6.17} & \vacNum{11.01} & \vacNum{16.95} & \vacNum{25.85} \\
\midrule
\multirow{5}{*}{\rotatebox[origin=c]{90}{LPIPS$\downarrow$}} & w/o neural texture & \vacNum{0.230} & \vacNum{0.180} & \vacNum{0.143} & \vacNum{0.122} & \vacNum{0.096} & \vacNum{0.084} \\
 & w/o neural shading & \vacNum{0.327} & \vacNum{0.257} & \vacNum{0.212} & \vacNum{0.175} & \vacNum{0.151} & \vacNum{0.134} \\
 & w/o image processing & \vacNext{0.196} & \vacNext{0.145} & \vacNext{0.119} & \vacNext{0.095} & \vacNext{0.082} & \vacNext{0.073} \\
 & w/o both branches & \vacNum{0.337} & \vacNum{0.265} & \vacNum{0.218} & \vacNum{0.180} & \vacNum{0.154} & \vacNum{0.136} \\
 & \cellcolor{vacOurs}\textbf{Full model} & \vacBest{0.190} & \vacBest{0.139} & \vacBest{0.112} & \vacBest{0.090} & \vacBest{0.078} & \vacBest{0.069} \\
\midrule
\multirow{5}{*}{\rotatebox[origin=c]{90}{DISTS$\downarrow$}} & w/o neural texture & \vacNum{0.120} & \vacNum{0.094} & \vacNum{0.070} & \vacNum{0.060} & \vacNum{0.049} & \vacNum{0.042} \\
 & w/o neural shading & \vacNum{0.168} & \vacNum{0.128} & \vacNum{0.101} & \vacNum{0.083} & \vacNum{0.072} & \vacNum{0.065} \\
 & w/o image processing & \vacNext{0.103} & \vacNext{0.075} & \vacNext{0.058} & \vacNext{0.045} & \vacNext{0.039} & \vacNext{0.035} \\
 & w/o both branches & \vacNum{0.171} & \vacNum{0.132} & \vacNum{0.105} & \vacNum{0.085} & \vacNum{0.074} & \vacNum{0.067} \\
 & \cellcolor{vacOurs}\textbf{Full model} & \vacBest{0.101} & \vacBest{0.072} & \vacBest{0.054} & \vacBest{0.042} & \vacBest{0.036} & \vacBest{0.032} \\
\midrule
\multirow{5}{*}{\rotatebox[origin=c]{90}{PSNR$\uparrow$}} & w/o neural texture & \vacNum{26.208} & \vacNum{27.842} & \vacNum{29.280} & \vacNum{30.258} & \vacNum{31.119} & \vacNum{31.722} \\
 & w/o neural shading & \vacNext{27.069} & \vacNext{28.616} & \vacNext{29.855} & \vacNext{30.947} & \vacNext{31.607} & \vacNext{32.169} \\
 & w/o image processing & \vacNum{26.443} & \vacNum{28.116} & \vacNum{29.401} & \vacNum{30.527} & \vacNum{31.221} & \vacNum{31.829} \\
 & w/o both branches & \vacBest{27.107} & \vacBest{28.647} & \vacBest{29.895} & \vacBest{30.997} & \vacBest{31.676} & \vacBest{32.253} \\
 & \cellcolor{vacOurs}\textbf{Full model} & \vacNum{26.386} & \vacNum{28.070} & \vacNum{29.355} & \vacNum{30.494} & \vacNum{31.185} & \vacNum{31.795} \\
\bottomrule
\end{tabular}}%
\par\endgroup
\end{table}

\subsection{Main Comparison}\label{sec:comparison}
Figure~\ref{fig:vac-rd} and Table~\ref{tab:vac-table} show that VaC achieves the lowest average LPIPS, DISTS, and FID on both datasets over the common rate interval.
These gains come at some cost in PSNR relative to \mbox{DCVC-RT}. VaC achieves similar average PSNR to S$^2$VC and outperforms the other three generative codecs by 3.48--4.14\,dB.

The visual comparisons in Figure~\ref{fig:vac-spatial} show how these differences affect individual frames.
\mbox{DCVC-RT} tends to smooth out fine textures and blur intricate structures. Generative codecs recover richer textures but sometimes alter the original content.
In Cactus, for instance, several generative codecs distort the text on the playing card. Our reconstruction preserves the original lettering and recovers more of the fine texture on the pot than \mbox{DCVC-RT}.

Figure~\ref{fig:vac-dynamic} extends the comparison to regions where fine details change rapidly.
In the \mbox{DCVC-RT} reconstruction, much of the spray around the dog in ShakeNDry disappears, and the railing in BQTerrace blends into the water.
Generative codecs recover more texture, but some introduce repetitive patterns on the water and distort the railing.
Our method retains more of the spray and the ripples while keeping the railing distinct from the water.

In Figure~\ref{fig:vac-stability}, we assess temporal stability by stacking vertical profiles from nearly static regions across frames.
Generative codecs such as \mbox{GLC-Video}, \mbox{GVC-RT}, and YODA exhibit varying degrees of edge jitter and color flicker.
VaC and \mbox{DCVC-RT} maintain more stable horizontal bands, closely resembling those of the reference.
Our program can reuse a surface's appearance across frames while allowing other parts of the scene to change independently.

\begin{figure}[!b]
\centering
\ifdefined\VaCReview
  \resizebox{0.91\linewidth}{!}{\input{vac/shared_body}}%
\else
  \input{vac/shared_body}%
\fi%
\par
\caption{\input{vac/shared_caption}}\label{fig:vac-shared}%
{\small\vspace{-\dp\strutbox}}%
\end{figure}

\begin{figure*}[!t]
\centering
\ifdefined\VaCReview
  \resizebox{0.96\linewidth}{!}{\input{vac/agent_figure_body}}%
\else
  \input{vac/agent_figure_body}%
\fi%
\par
\caption{\input{vac/agent_figure_caption}}\label{fig:vac-agent}
\par\vspace{0.1in}
\begingroup
\makeatletter\def\@captype{table}\makeatother
\captionsetup{position=top}
\caption{\input{vac/agent_table_caption}}\label{tab:vac-agent}
\begingroup\centering
\fontsize{7.5}{8.6}\selectfont
\setlength{\tabcolsep}{2.15pt}\setlength{\arrayrulewidth}{0.26pt}
\renewcommand{\arraystretch}{1.16}\setlength{\aboverulesep}{0.22ex}\setlength{\belowrulesep}{0.32ex}
\definecolor{vacFirst}{HTML}{FBE2D8}\definecolor{vacSecond}{HTML}{FFF0D9}\definecolor{vacOurs}{gray}{0.95}
\newcommand{\vacBar}[2]{{\color[HTML]{#1}\rule{#2pt}{5.6pt}}}
\newcommand{\vacKey}[3]{%
  \ooalign{\hfil\raisebox{0.8pt}{#1}\hfil\cr
    \hfil\raisebox{-1.55pt}[0pt][0pt]{\color[HTML]{#2}\rule{#3pt}{1pt}}\hfil\cr}}
\newcommand{\vacBest}[1]{\cellcolor{vacFirst}\textbf{#1}}
\newcommand{\vacNext}[1]{\cellcolor{vacSecond}#1}
\resizebox{\linewidth}{!}{%
\begin{tabular}{@{}clc|ccccccccc|cc>{\columncolor{white}[\tabcolsep][0pt]}c@{}}
\toprule
\multicolumn{2}{@{}c}{\multirow{2}{*}[-0.32ex]{\textbf{Agent variant}}} & \multirow{2}{*}[-0.32ex]{\textbf{Allocation}} & \multicolumn{9}{c|}{\textbf{Packet contents (kB)}} & \multicolumn{3}{c@{}}{\textbf{Mean quality}} \\
\cmidrule(lr){4-12}\cmidrule(lr){13-15}
 & & & \multicolumn{1}{c}{\vacKey{RGB}{406A90}{24.5}} & \multicolumn{1}{c}{\vacKey{Neural tex.}{E5A137}{32}} & \multicolumn{1}{c}{\vacKey{Shader}{248B7D}{22.5}} & \multicolumn{1}{c}{\vacKey{Geo.}{A7C4D8}{20.8}} & \multicolumn{2}{c}{\vacKey{\makebox[17pt]{Cam.}\hspace{4.3pt}\makebox[24pt]{Motion}}{987BA9}{45.3}} & \multicolumn{2}{c}{\vacKey{\makebox[17pt]{Code}\hspace{4.3pt}\makebox[18.5pt]{Other}}{465263}{39.8}} & \multicolumn{1}{c|}{Total} & LPIPS$\downarrow$ & DISTS$\downarrow$ & PSNR$\uparrow$ \\
\midrule
\multirow{5}{*}{\rotatebox[origin=c]{90}{\textbf{ParkScene}}} & Vanilla Agent & \makebox[43pt][l]{\vacBar{406A90}{35.77514}\vacBar{A7C4D8}{1.29545}\vacBar{987BA9}{0.82933}\vacBar{465263}{0.70033}} & \makebox[25pt][r]{124.797} & \textemdash & \textemdash & \makebox[21pt][r]{4.519} & \makebox[17pt][r]{1.785} & \makebox[17pt][r]{1.108} & \makebox[17pt][r]{2.245} & \makebox[17pt][r]{0.198} & \textbf{134.652} & 0.4151 & 0.1608 & 22.598 \\
 & Two-stage coding & \makebox[43pt][l]{\vacBar{406A90}{33.58185}\vacBar{A7C4D8}{3.21411}\vacBar{987BA9}{0.45781}\vacBar{465263}{1.13491}} & \makebox[25pt][r]{117.146} & \textemdash & \textemdash & \makebox[21pt][r]{11.212} & \makebox[17pt][r]{1.135} & \makebox[17pt][r]{0.462} & \makebox[17pt][r]{3.360} & \makebox[17pt][r]{0.599} & \textbf{133.914} & 0.3448 & 0.1528 & 26.141 \\
 & + Error feedback & \makebox[43pt][l]{\vacBar{406A90}{33.58185}\vacBar{A7C4D8}{3.21468}\vacBar{987BA9}{0.46440}\vacBar{465263}{1.29516}} & \makebox[25pt][r]{117.146} & \textemdash & \textemdash & \makebox[21pt][r]{11.214} & \makebox[17pt][r]{1.135} & \makebox[17pt][r]{0.485} & \makebox[17pt][r]{3.919} & \makebox[17pt][r]{0.599} & \textbf{134.498} & 0.3139 & 0.1211 & 26.154 \\
 & + Bit feedback & \makebox[43pt][l]{\vacBar{406A90}{34.26240}\vacBar{A7C4D8}{2.29563}\vacBar{987BA9}{0.36665}\vacBar{465263}{1.52191}} & \makebox[25pt][r]{119.520} & \textemdash & \textemdash & \makebox[21pt][r]{8.008} & \makebox[17pt][r]{0.871} & \makebox[17pt][r]{0.408} & \makebox[17pt][r]{3.961} & \makebox[17pt][r]{1.348} & \textbf{134.116} & \vacNext{0.2915} & \vacNext{0.1126} & \vacBest{26.264} \\
 & \cellcolor{vacOurs}\textbf{Full} (differentiable shading) & \cellcolor{vacOurs}\makebox[43pt][l]{\vacBar{406A90}{29.00207}\vacBar{E5A137}{3.12123}\vacBar{248B7D}{2.13968}\vacBar{A7C4D8}{1.57896}\vacBar{987BA9}{0.63353}\vacBar{465263}{1.94876}} & \cellcolor{vacOurs}\makebox[25pt][r]{101.170} & \cellcolor{vacOurs}\makebox[21pt][r]{10.888} & \cellcolor{vacOurs}\makebox[17pt][r]{7.464} & \cellcolor{vacOurs}\makebox[21pt][r]{5.508} & \cellcolor{vacOurs}\makebox[17pt][r]{0.904} & \cellcolor{vacOurs}\makebox[17pt][r]{1.306} & \cellcolor{vacOurs}\makebox[17pt][r]{5.066} & \cellcolor{vacOurs}\makebox[17pt][r]{1.732} & \cellcolor{vacOurs}\textbf{134.038} & \vacBest{0.1724} & \vacBest{0.0779} & \vacNext{26.167} \\
\midrule
\multirow{5}{*}{\rotatebox[origin=c]{90}{\textbf{YachtRide}}} & Early direct & \makebox[43pt][l]{\vacBar{406A90}{34.95269}\vacBar{A7C4D8}{1.76013}\vacBar{987BA9}{0.76167}\vacBar{465263}{1.13262}} & \makebox[25pt][r]{121.928} & \textemdash & \textemdash & \makebox[21pt][r]{6.140} & \makebox[17pt][r]{0.394} & \makebox[17pt][r]{2.263} & \makebox[17pt][r]{3.089} & \makebox[17pt][r]{0.862} & \textbf{134.676} & 0.2562 & 0.0912 & 22.398 \\
 & Two-stage coding & \makebox[43pt][l]{\vacBar{406A90}{37.97559}\vacBar{A7C4D8}{2.15201}\vacBar{987BA9}{0.62522}\vacBar{465263}{1.59874}} & \makebox[25pt][r]{132.473} & \textemdash & \textemdash & \makebox[21pt][r]{7.507} & \makebox[17pt][r]{0.378} & \makebox[17pt][r]{1.803} & \makebox[17pt][r]{4.350} & \makebox[17pt][r]{1.227} & \textbf{147.738} & 0.2388 & 0.0925 & 24.681 \\
 & + Error feedback & \makebox[43pt][l]{\vacBar{406A90}{37.97187}\vacBar{A7C4D8}{2.19615}\vacBar{987BA9}{0.65389}\vacBar{465263}{1.45340}} & \makebox[25pt][r]{132.460} & \textemdash & \textemdash & \makebox[21pt][r]{7.661} & \makebox[17pt][r]{0.378} & \makebox[17pt][r]{1.903} & \makebox[17pt][r]{4.747} & \makebox[17pt][r]{0.323} & \textbf{147.472} & 0.2187 & 0.0788 & 24.789 \\
 & + Bit feedback & \makebox[43pt][l]{\vacBar{406A90}{37.85835}\vacBar{A7C4D8}{2.19587}\vacBar{987BA9}{0.65389}\vacBar{465263}{1.45455}} & \makebox[25pt][r]{132.064} & \textemdash & \textemdash & \makebox[21pt][r]{7.660} & \makebox[17pt][r]{0.378} & \makebox[17pt][r]{1.903} & \makebox[17pt][r]{4.752} & \makebox[17pt][r]{0.322} & \textbf{147.079} & \vacNext{0.1809} & \vacBest{0.0538} & \vacNext{24.839} \\
 & \cellcolor{vacOurs}\textbf{Full} (differentiable shading) & \cellcolor{vacOurs}\makebox[43pt][l]{\vacBar{406A90}{32.49739}\vacBar{E5A137}{3.15907}\vacBar{248B7D}{1.93701}\vacBar{A7C4D8}{0.18834}\vacBar{987BA9}{1.96969}\vacBar{465263}{1.78679}} & \cellcolor{vacOurs}\makebox[25pt][r]{113.363} & \cellcolor{vacOurs}\makebox[21pt][r]{11.020} & \cellcolor{vacOurs}\makebox[17pt][r]{6.757} & \cellcolor{vacOurs}\makebox[21pt][r]{0.657} & \cellcolor{vacOurs}\makebox[17pt][r]{0.397} & \cellcolor{vacOurs}\makebox[17pt][r]{6.474} & \cellcolor{vacOurs}\makebox[17pt][r]{4.566} & \cellcolor{vacOurs}\makebox[17pt][r]{1.667} & \cellcolor{vacOurs}\textbf{144.901} & \vacBest{0.1278} & \vacNext{0.0553} & \vacBest{26.439} \\
\bottomrule
\end{tabular}%
}\par\endgroup%
\par\endgroup
\end{figure*}

\subsection{Effect of Differentiable Shading}\label{sec:shading-study}
Figure~\ref{fig:vac-shared} shows how a single neural shader reconstructs different surface textures in each video.
In YachtRide, for instance, the shader recovers both the circular rim on the hull and the fine ripples on the water.
The neural texture supplies local features that let the shader predict different details even where the base colors are similar.

Across all six rates in Table~\ref{tab:vac-shading-ablation}, the shared shader reduces LPIPS and DISTS even without a neural texture, though PSNR also falls.
Restoring the neural texture lowers both distances further and recovers some of the lost PSNR.
Image processing adds a smaller, consistent perceptual gain.
At 0.011 bpp, enabling both branches roughly halves LPIPS and DISTS while lowering PSNR by 0.50\,dB.

To test the value of local features under a fixed budget, we shifted bits from the base texture to neural shading on ParkScene (details in Appendix~\ref{app:coding}).
Before shading, the finer texture yielded lower LPIPS on all sampled frames.
After fitting, the coarser texture with local features achieved lower LPIPS and DISTS on \emph{every} frame at a cost of 0.42\,dB in PSNR.
An encoder that judged the base textures alone would have made the opposite allocation.

\subsection{Effect of Error and Bit Feedback}
\label{sec:agent-ablation}
To evaluate how our design guides the coding agent, we compare direct coding with our two-stage strategy under the same bit budget for each sequence. As shown in Table~\ref{tab:vac-agent}, reconstructing the scene before compression improves PSNR by 3\,dB on average.

We next examine how feedback affects perceptual quality under the same budget. Figure~\ref{fig:vac-agent} compares two-stage coding alone, with error feedback, and with both error and bit feedback. Error feedback helps the agent recover missing structures, such as the canopy supports in YachtRide. Under a fixed budget, the agent must also decide where it can afford to spend fewer bits. On ParkScene, bit feedback leads the agent to encode geometry more compactly and update the cyclist's appearance more frequently. On~YachtRide, the agent spends fewer bits on the wake and more on the hull and shoreline, with less than a 1\% change in the total size of the RGB textures. Together, the two feedback signals reduce LPIPS by nearly 20\% on average relative to two-stage coding alone.

\section{Conclusion and Future Work}
\label{sec:future}

We introduced VaC, a framework for compressing video into executable scene programs. VaC reuses both data and computation. A texture can follow a surface across frames, while different surfaces can share a single neural shader. Our results show that a coarser base texture can yield better perceptual quality when the encoder spends the saved bits on shared shading.

\ifdefined\VaCReview\else\looseness=1\relax\fi
We could extend this reuse across videos by learning a shared library of neural materials and encoding only scene-specific texture variations.
Another direction is to guide a diffusion model with the agent's 3D proxy so that generated details follow moving surfaces, reducing flicker.
Finally, we could improve the proxy itself.
For simplicity and consistency, VaC currently builds it without external vision models.
This leaves room for the agent to isolate objects through segmentation and initialize their geometry with depth estimates or \mbox{feed-forward 3D reconstructions}.

\par

\pagebreak
\setlength{\parskip}{6pt}
\section*{AI Disclosure Statement}
Codex generates the scene programs in VaC. We also used it to assist in method development, experiments, data analysis, literature review, and writing. Codex and Claude assisted with figures. We checked results against experiment records and citations against the original publications.

\section*{Impact Statement}
VaC could make video more accessible over low-bandwidth connections. Synthesized details may misrepresent text or objects, so applications that require an exact record should retain the source. Players should isolate untrusted scene programs.

\bibliographystyle{icml2027}
\bibliography{references}
\onecolumn
\appendix
\section{Localizing Reconstruction Errors}
\label{app:errors}

We compute the error maps in Section~\ref{sec:reconstruction} for the uncompressed reconstruction $X^0$ and the decoded video $\widehat X_b$ against the same source frames.
Each map preserves the scale of the corresponding frame statistic.
The agent can thus compare a region's contribution before and after coding and use $U_t$ to follow the affected surface across frames.

\noindent\textbf{Pixel and structure maps.}
Averaging squared RGB differences over channels gives a pixel error map whose spatial mean is the frame's mean squared error.
For the structure term of DISTS~\citep{vacDists}, let $f_{\ell c}(q)$ and $\widehat f_{\ell c}(q)$ be the source and rendered features at location $q$ in channel $c$ of layer $\ell$, each with its own spatial mean removed.
With the normalized DISTS structure weights $\beta_{\ell c}$, the contribution of layer $\ell$ is
\begin{equation}
 m_\ell(q)=\sum_c \beta_{\ell c}
 \frac{\bigl(f_{\ell c}(q)-\widehat f_{\ell c}(q)\bigr)^2}
 {\langle f_{\ell c}^2\rangle_q+\langle\widehat f_{\ell c}^2\rangle_q+\epsilon},
 \label{eq:vac-dists-map}
\end{equation}
where $\langle\cdot\rangle_q$ averages over spatial locations and $\epsilon=10^{-6}$.
We upsample each layer's map to image resolution while preserving its mean.
The spatial mean of the summed map then equals the structure term of DISTS.

\vspace{4pt}\noindent\textbf{Regional perceptual error.}
For LPIPS~\citep{vacLpips}, we sum each layer's contributions within a region and divide by the total number of locations in that layer.
Summing over layers and grid cells recovers the frame's LPIPS.
An increase in a cell's error mainly between stored samples suggests a problem with temporal interpolation.

\section{Allocating Bits Across Scene Components}
\label{app:coding}
\begingroup

We measure the cost of each change by the difference in size between the two complete bitstreams.
The agent can encode RGB textures individually with AVIF~\citep{concolato2022avif} or jointly across time with AV1~\citep{rivaz2019av1}.
It selects the precision of each parameter group independently.
For YachtRide (Table~\ref{tab:vac-tex-examples}), we use 16 bits per pose increment and eight per shader weight.

To assess the effect of an edit on quality, we decode the base textures and refit the shading parameters using Eq.~\eqref{eq:vac-fit}.
For the YachtRide example below, we evaluate the initial program and its fitted variants on the same 17 full frames.
We divide each candidate's mean LPIPS and DISTS by the corresponding scores of the \emph{same initial program}.
Among candidates within budget, we select the one with the lowest average of these two ratios and decode the entire clip.

\vspace{4pt}\noindent\textbf{Spatial detail and temporal sampling.}
As the camera pans, the same points on the shoreline move across the image but retain their appearance in surface coordinates.
One panorama therefore covers the entire shot.
The water changes even in surface coordinates, so the agent trades quality per sample for more frequent updates (Table~\ref{tab:vac-tex-examples}).

\begin{table}[!h]
\centering
\caption{\textbf{Spatial and temporal bit allocation across three surfaces in YachtRide.} Sizes refer to the AVIF textures before packing.}
\label{tab:vac-tex-examples}
\small
\setlength{\tabcolsep}{7pt}
\renewcommand{\arraystretch}{1.09}
\begin{tabular*}{\linewidth}{@{\extracolsep{\fill}}lcrrr@{}}
\toprule
Surface & Resolution & Samples & AVIF quality & Size (kB) \\
\midrule
Shoreline        & $2968\times178$ &  1 & 47 &  6.816 \\
Distant water    & $1440\times468$ & 11 & 30 & 46.012 \\
Foreground waves & $1366\times358$ & 17 & 24 & 79.759 \\
\bottomrule
\end{tabular*}
\end{table}

\noindent
The optimal sampling frequency depends on both the temporal variation of a surface and the cost of encoding each observation. For the foreground waves, more frequent updates improve temporal fidelity but leave fewer bits for each texture. The resulting scene program occupies 272.655\,kB.

\vspace{4pt}\noindent\textbf{Bit allocation between base textures and neural shading.}
On ParkScene, we compare two ways of allocating the same bit budget between base textures and neural shading. The first uses a 94.0\,kB background texture and a neural shader without local features. The second reduces the texture size to 80.6\,kB and allocates an additional 11.4\,kB to neural shading, including a binary neural texture.

Before shading, the finer base texture achieves lower LPIPS. After optimization, however, the second allocation yields better perceptual quality, reducing LPIPS from 0.1955 to 0.1805 and DISTS from 0.0919 to 0.0853 over the full sequence, while reducing the program size from 133.7 to 131.7\,kB.
\par\endgroup

\section{Implementation Details and Evaluation Protocol}
\label{app:protocol}

\noindent\textbf{Baseline evaluation.}
We run GLC-Video, GVC-RT, and YODA on both datasets. We also cross-check selected operating points against published results at comparable bitrates. We extract the VTM-17.0, DCVC-RT, and S$^2$VC curves from Figures~6 and~10 of \citet{xue2026s2vc} and the HEVC-B FID curve for GLC-Video from \citet{dang2026gvcrt}.

\noindent\textbf{Rate--distortion comparisons.}
We measure the rate in bits per pixel (bpp) from the complete bitstream.
We average framewise LPIPS, DISTS, and RGB PSNR within each sequence and then across sequences.
Following S$^2$VC~\citep{xue2026s2vc}, we compute FID using Inception features extracted from $49$ overlapping $256\times256$ patches per frame, pooled across all frames in each dataset.

For each dataset and metric, we interpolate the scores as a function of log bpp using piecewise cubic Hermite interpolation~\citep{herglotz2024bd}.
We integrate the difference between each method and VTM-17.0 over the log-rate interval corresponding to 0.010--0.015 bpp and divide by its width~\citep{bjontegaard2001calculation}.
Each dataset contributes equally to the reported average.
The differences are in the original units of each metric. In Figure~\ref{fig:vac-teaser}, we normalize each metric to $[0,1]$ across the methods and datasets shown in Table~\ref{tab:vac-table}, reversing the scale for LPIPS and DISTS so that larger values indicate better results.

\vspace{4pt}\noindent\textbf{Visual comparisons.}
For Figures~\ref{fig:vac-spatial}--\ref{fig:vac-stability}, we compare methods at similar bitrates for each sequence, as reported in Table~\ref{tab:visual-rates}.
All methods use the same source frames, regions, and time indices. For Figure~\ref{fig:vac-stability}, we use a common crop trajectory and average the five pixel columns in each marked band to obtain a vertical profile per frame.

\begin{table}[!h]
\centering
\caption{\textbf{Rates for the visual comparisons} in $10^{-3}$ bits per pixel. GLC-Video uses entropy estimates. The other columns use measured bitstream sizes.}
\label{tab:visual-rates}
\small
\setlength{\tabcolsep}{4pt}
\renewcommand{\arraystretch}{1.1}
\begin{tabular*}{\linewidth}{@{\extracolsep{\fill}}lrrrrr@{}}
\toprule
Sequence & DCVC-RT & GLC-Video & GVC-RT & YODA & VaC \\
\midrule
BQTerrace & 13.051 & 13.943 & 14.011 & 13.436 & 13.308 \\
Cactus & 16.051 & 15.678 & 14.898 & 15.886 & 15.714 \\
ParkScene & 5.516 & 5.772 & 5.625 & 5.412 & 5.387 \\
YachtRide & 10.907 & 10.913 & 10.135 & 10.986 & 10.957 \\
ShakeNDry & 11.904 & 10.193 & 10.180 & 11.737 & 11.496 \\
ReadySetGo & 11.085 & 11.278 & 11.599 & 11.195 & 11.073 \\
HoneyBee & 6.950 & 6.845 & 6.473 & 6.895 & 6.872 \\
\bottomrule
\end{tabular*}
\end{table}

\noindent\textbf{Ablation studies.}
We evaluate differentiable shading across all six bitrates on both datasets. To study how feedback guides bit allocation under a tight budget, we match the lowest bitrate evaluated for YODA on each sequence. This gives budgets of 134.679\,kB for ParkScene and 147.789\,kB for YachtRide.

\section{Decoding on the Recorded Trajectory}
\label{app:decode}

On Jockey, we replace the full transformation from object coordinates to 3D space and back to the image with a direct computation of projected positions, depths, and texture coordinates.
For surfaces that project to the same location, we discard the hidden portions and retain depth testing where moving parts can occlude one another.
This reduces the number of triangles per frame from 187,820 to 85,990.

On an RTX 4080 SUPER, the specialized decoder reduces median end-to-end decoding time from 5.082 to 4.184 seconds, a 17.7\% improvement, while adding only 505 bytes to the approximately 130\,kB program. Across all six bitrates, the changes in mean LPIPS and DISTS remain below $10^{-5}$, with PSNR changes below $10^{-4}$\,dB.

\end{document}